\documentclass{article} 

\usepackage{amsmath,amsfonts,bm}

\def\eqref#1{equation~\ref{#1}}

\def\1{\bm{1}}

\DeclareMathAlphabet{\mathsfit}{\encodingdefault}{\sfdefault}{m}{sl}
\SetMathAlphabet{\mathsfit}{bold}{\encodingdefault}{\sfdefault}{bx}{n}

\usepackage[dvipsnames]{xcolor}
\usepackage{hyperref}
\hypersetup{
    colorlinks=true,
	citecolor=MidnightBlue,
	linkcolor=MidnightBlue,
	urlcolor=MidnightBlue
}
\usepackage{solis,times}

\usepackage{microtype}
\usepackage{url}
\usepackage{booktabs}
\usepackage{float}
\usepackage{graphicx}
\usepackage{subcaption}
\usepackage{placeins}
\usepackage[capitalise,nameinlink]{cleveref}
\crefname{figure}{Fig.}{Figs.}
\Crefname{figure}{Figure}{Figures}
\crefname{table}{Tab.}{Tabs.}
\Crefname{table}{Table}{Tables}

\newcommand{\ours}{Solis}
\title{\ours{}: Streaming Unified World Models\\for Robotic Interaction}
\author{%
  \textbf{Chenming Zhang}$^{1,*}$\qquad
  \textbf{Wenzhao Zheng}$^{2,*,\dagger}$\qquad
  \textbf{Ruiqi Song}$^{3}$\\
  \textbf{Ruilin Wang}$^{3}$\qquad
  \textbf{Long Chen}$^{3,\ddagger}$\qquad
  \textbf{Nanning Zheng}$^{1,\ddagger}$}
\newcommand{\solisaffiliations}{%
  $^{1}$\,Xi'an Jiaotong University\qquad
  $^{2}$\,University of California, Berkeley\\
  $^{3}$\,Institute of Automation, Chinese Academy of Sciences}
\newcommand{\solisroles}{%
  $^{*}$\, Equal contribution\qquad
  $^{\dagger}$\, Project leader\qquad
  $^{\ddagger}$\, Corresponding authors\\[3pt]
  {\normalsize\href{https://solis-robotics.github.io/}{\textbf{Project Page}}%
   \enspace\textperiodcentered\enspace
   \href{https://github.com/solis-robotics/Solis}{\textbf{Code}}}}
\hypersetup{
  pdftitle={Solis: Streaming Unified World Models for Robotic Interaction},
  pdfauthor={Chenming Zhang, Wenzhao Zheng, Ruiqi Song, Ruilin Wang, Long Chen, Nanning Zheng}
}

\begin{document}

\maketitle

\begin{abstract}
Robotic interaction couples actions, changes in the environment, and progress toward a task.
Modeling these modalities jointly offers a foundation for both generating actions toward desired outcomes and anticipating the consequences of actions.
We present \textbf{\ours{}}, a streaming unified world model that learns a joint distribution over observations, actions, and progress-derived values using a single video diffusion transformer.
Using different inputs as conditions, the same model can be used for simulation, planning, or evaluation.
For practical deployment, closed-loop feedback is important for adapting to changes in the environment, yet restarting diffusion sampling after every observation makes frequent feedback costly.
To address this, we employ temporal block-causal attention and natively pretrain our model with independently sampled chunk noise levels.
At inference, we adopt a rolling diffusion schedule to maintain future video, action, and value chunks at progressively increasing noise levels: the leading chunk becomes executable while later chunks remain partially denoised.
After execution, the horizon shifts with a new observation and a fresh noise chunk enters.
This design raises feedback frequency without extra computational cost.
With cross-embodiment pretraining and per-benchmark post-training, \ours{} achieves an average closed-loop success rate of 98.4\% across the four LIBERO suites. Across all 50 RoboTwin~2.0 tasks, its average success rates are 88.94\% and 87.60\% in clean and randomized scenes, respectively.
Furthermore, \ours{} shows strong future prediction and accurate value estimation for task evaluation.

\end{abstract}

\begin{figure}[h]
\centering
\makeatletter
\ifdefined\Gread@transgroupfalse
  \let\Gread@transgrouptrue\Gread@transgroupfalse
\fi
\makeatother
\includegraphics[width=0.62\textwidth]{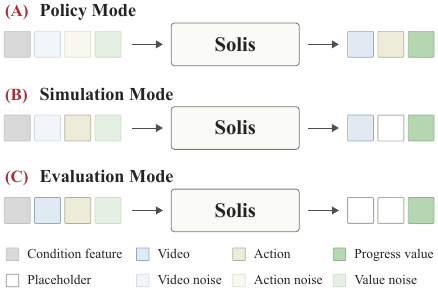}
\vspace{-2mm}
\caption{One trajectory and three conditional tasks. Observed video, state, and instruction condition a shared video transformer. Each future chunk contains frame, action, and value slots. Supplying actions selects world-model mode. Supplying a target value selects policy mode. Supplying both actions and visual observations selects evaluator mode.}
\label{fig:teaser}
\vspace{-5mm}
\end{figure}

\section{Introduction}
\label{sec:intro}

Recent advances in robot learning have enabled robots to follow natural-language instructions and perform diverse manipulation tasks across objects and environments \citep{zitkovich2023rt2,kim2024openvla,dreamzero2026}.
Vision-language-action (VLA) models transfer semantic knowledge from pretrained vision-language models to robot control, mapping observations and language instructions to executable actions \citep{zitkovich2023rt2,kim2024openvla}.
World-action models (WAMs) further couple action generation with predictions of future observations, letting robots use anticipated scene evolution to generate and evaluate actions \citep{dreamzero2026,cosmospolicy2026}.

Most existing world-action models connect action generation with future visual prediction, while value estimation provides a way to assess the predicted outcomes \citep{dreamzero2026,cosmospolicy2026}.
These quantities describe complementary aspects of the same future interaction, motivating a unified distribution over observations, actions, and values.
Such a formulation expresses simulation, action generation, and evaluation as different conditional queries to a shared model.
Maintaining this unified prediction process during closed-loop control requires the joint trajectory to remain revisable as new observations arrive.
Restarting diffusion at every control query regenerates the trajectory from noise and makes frequent feedback computationally expensive.
This motivates a unified model that retains and progressively refines a joint future trajectory across control cycles, producing executable actions while updating their predicted visual consequences and values.

We present \textbf{\ours{}}, a streaming unified world model for continuous closed-loop robot control.
\ours{} treats observations, actions, and progress-derived values as different modalities of a shared future trajectory and learns their joint distribution using a single video diffusion transformer, supporting simulation, planning, and evaluation within the same model (Figure~\ref{fig:teaser}).
For example, conditioning on actions lets the model predict visual outcomes and their values, while conditioning on target values lets it generate actions and visual futures.
To support continuous refinement of this joint trajectory, we employ temporal block-causal attention, allowing video, action, and value tokens to interact within each chunk while restricting temporal attention to the current and preceding chunks.
During robot-data pretraining, we adopt diffusion forcing to independently sample noise levels across chunks and share each level among the predicted modalities within a chunk.
This prepares the model to jointly refine future predictions at different stages of denoising.
At inference, we adopt a rolling diffusion scheme to maintain future chunks at progressively increasing noise levels, so the leading chunk reaches zero noise and supplies executable actions while later chunks remain partially denoised.
After execution, the model removes the leading chunk, shifts the retained chunks forward with their latent states and noise levels intact, and appends a new chunk initialized with pure noise.
New camera and proprioceptive observations refresh the conditioning context and guide the remaining denoising of the retained video, action, and value predictions.
This process refines the same joint future under successive observations and spreads its denoising across control cycles.

We pretrain \ours{} across embodiments on DROID, RoboMIND, and AgiBot World \citep{khazatsky2024droid,wu2024robomind,agibotworld2025}, followed by post-training on each benchmark.
We evaluate closed-loop control on the four LIBERO suites \citep{liu2023libero} and all 50 bimanual manipulation tasks from RoboTwin~2.0 \citep{chen2025robotwin2}.
Using joint generation and rolling diffusion, \ours{} achieves an average success rate of 98.4\% on LIBERO and 88.94\% and 87.60\% on RoboTwin~2.0 under clean and randomized scene settings, respectively.
\ours{} also shows strong future prediction abilities and estimates accurate values for task evaluation.

\section{Related Work}
\label{sec:related}

\textbf{Video Models for Robot Control.}
Pretrained video generators provide priors for how scenes change under interaction \citep{wan2025,nvidia2025cosmos}.
One line of work infers actions from generated future frames \citep{du2023unipi}.
Other methods adapt video backbones for action prediction \citep{wu2024gr1} or train action heads on video features \citep{hu2025vpp,mimicvideo2025}.
Action-conditioned video models predict the consequences of a proposed control sequence \citep{bruce2024genie,nvidia2025cosmos}.
\ours{} builds on video priors to jointly model observations, actions, and progress-derived values, unifying simulation, action generation, and evaluation.

\textbf{Joint Video and Action Generation.}
Joint generative models capture the relationship between robot actions and visual dynamics, supporting forward prediction, inverse dynamics, and policy learning through different conditioning patterns \citep{zhu2025uwm,li2025uva}.
Existing architectures integrate the two modalities through shared latent representations or coupled prediction modules, using pretrained video models to support action generation \citep{cosmospolicy2026,dreamzero2026,fastwam2026}.
Value prediction further extends this formulation to evaluating imagined outcomes and selecting actions through model-based planning \citep{cosmospolicy2026}.
\ours{} couples a unified conditional model of observations, actions, and progress-derived values with rolling inference, retaining partially denoised joint trajectories for continued refinement across control queries.

\textbf{Streaming Diffusion.}
Streaming diffusion combines causal temporal modeling with incremental sampling to generate sequences beyond a fixed prediction horizon \citep{chen2024diffusionforcing,yin2025causvid,huang2025selfforcing}.
Independent noise levels across temporal chunks allow a single model to refine predictions at different stages of denoising, while few-step generation and cached temporal context reduce inference computation \citep{chen2024diffusionforcing,yin2025causvid,huang2025selfforcing}.
Rolling schedules jointly denoise future video chunks at progressively increasing noise levels, emit the leading chunk, and append new noise as the window advances \citep{rollingforcing2025}.
Related robotic policies retain partially denoised action buffers and refine future actions under new observations, amortizing sampling across feedback updates \citep{hoeg2024sdp}.
Causal attention across buffered action chunks further supports incremental decoding and continuous execution in vision-language-action models \citep{li2026flashvla}.
\ours{} extends this rolling formulation to joint prediction of observations, actions, and progress-derived values within a single video diffusion transformer.
Each feedback update refines all three modalities in the retained trajectory, so future actions, their predicted visual consequences, and associated values are updated together as control proceeds.

\section{Method}
\label{sec:method}

In this section, we present \ours{}, a unified world model that generates future observations, actions, and value trajectories from the observed context. Section~\ref{sec:method:problem} formulates the unified world modeling and its support for three conditional modes: world model, policy, and evaluator. Section~\ref{sec:method:sequence} further introduces the instantiation of the unified formulation by introducing a shared multimodal trajectory representation and the temporal block-causal attention to support streaming refinement. Section~\ref{sec:method:streaming} details the training and sampling strategy.

\subsection{Unified World Modeling}
\label{sec:method:problem}

Given a language instruction $l$, the robot aims to generate actions that complete the specified task using the information observed so far.
At control step $t$, the robot receives a visual observation $\mathbf{o}_t$ and a proprioceptive state $\mathbf{q}_t$.
We denote the available context by $\mathbf{c}_t = (\mathbf{o}_{t-P+1:t}, \mathbf{q}_t, l)$, where $P$ is the observation history length and additional camera histories are included when available.
For a prediction horizon of $N$ steps, a policy models the future action sequence $\mathbf{a} = \mathbf{a}_{t:t+N-1}$ through
\begin{equation}
p_\theta\big(\mathbf{a} \,\big|\, \mathbf{c}_t\big).
\label{eq:policy-formulation}
\end{equation}

World-action models augment action prediction with the future observations $\mathbf{o} = \mathbf{o}_{t+1:t+N}$ produced by those actions, relating executable behavior to its visual consequences \citep{zhu2025uwm,li2025uva,dreamzero2026}.
This yields a joint model of actions and future observations,
\begin{equation}
p_\theta\big(\mathbf{o},\, \mathbf{a} \,\big|\, \mathbf{c}_t\big).
\label{eq:wam-formulation}
\end{equation}

A general embodied agent should perceive its environment, predict how it will change, act toward a goal, and evaluate progress toward that goal.
The observed context supports perception, while future observations, actions, and values describe the outcomes, behavior, and progress of the same interaction.
This motivates \ours{} to model these future quantities jointly, with a value trajectory $\mathbf{V} = V_{t+1:t+N}$ accompanying the visual and action predictions.
The value supervision is derived from demonstration progress.
\ours{} learns the unified distribution
\begin{equation}
p_\theta\big(\mathbf{o},\, \mathbf{a},\, \mathbf{V} \,\big|\, \mathbf{c}_t\big).
\label{eq:joint}
\end{equation}
During training, randomized conditioning masks expose the same model to both joint generation and conditional prediction of the component modalities.
At inference, supplied future variables are held fixed and the remaining variables are sampled from the conditional distribution, without retraining or introducing separate prediction networks.
This supports three conditional modes.

\textbf{World-Model Mode.}
Given a candidate action sequence and the observed context, the model predicts future observations and their associated values through
\begin{equation}
p_\theta\big(\mathbf{o},\, \mathbf{V} \,\big|\, \mathbf{a},\, \mathbf{c}_t\big).
\label{eq:world-model-mode}
\end{equation}
The visual predictions simulate the consequences of the supplied actions, and the value predictions estimate the corresponding task progress, supporting evaluation before execution.

\textbf{Policy Mode.}
Given a target value trajectory that specifies the desired evolution of task progress, the model generates actions and future observations through
\begin{equation}
p_\theta\big(\mathbf{o},\, \mathbf{a} \,\big|\, \mathbf{V},\, \mathbf{c}_t\big).
\label{eq:policy-mode}
\end{equation}
This mode enables value-conditioned planning, with visual predictions for the generated actions.

\textbf{Evaluator Mode.}
Given an action sequence and its corresponding visual observations, the model predicts the value trajectory through
\begin{equation}
p_\theta\big(\mathbf{V} \,\big|\, \mathbf{o},\, \mathbf{a},\, \mathbf{c}_t\big).
\label{eq:evaluator-mode}
\end{equation}
This mode evaluates task progress along a fixed visual-action trajectory.

To instantiate the unified world model formulated in Section~\ref{sec:method:problem}, we organize each future chunk into aligned visual, action, and value slots and employ a temporal block-causal attention design to support closed-loop streaming refinement.

\subsection{Temporal Causal Multimodal Diffusion}
\label{sec:method:sequence}

To expose observations, actions, and values to the same backbone, we represent them as frame-shaped latent slots and jointly denoise them with a video diffusion transformer.
Temporal block-causal attention couples modalities within each chunk while keeping chunks causally ordered.

\textbf{Multimodal Trajectory Representation.}
We divide the future into $H$ chunks of $n$ frames, so $N=nH$.
Chunk $c \in \{1,\ldots,H\}$ gathers its frames $\mathbf{o}_c = \mathbf{o}_{t+n(c-1)+1:t+nc}$, the actions that produce them, $\mathbf{a}_c = \mathbf{a}_{t+n(c-1):t+nc-1}$, and their value labels $\mathbf{V}_c = V_{t+n(c-1)+1:t+nc}$.
A causal video autoencoder maps each future frame chunk to a visual latent $\mathbf{z}^{o}_c$ of shape $C\times h\times w$.
Actions and values are tiled into the same latent shape with an operator $\mathcal{T}$, and a read-out operator $\mathcal{R}$ recovers each vector by averaging its repeated copies.
Each chunk therefore contains a visual slot, an action slot, and a value slot.
The sequence places the conditioning slots first and then the future chunks:
\begin{equation}
\mathbf{S} = \big(\mathbf{S}_{\mathrm{cond}},\
\underbrace{\mathbf{z}^{o}_1,\ \mathcal{T}(\mathbf{a}_1),\ \mathcal{T}(\mathbf{V}_1)}_{\mathrm{chunk}\,1},\
\ldots,\
\underbrace{\mathbf{z}^{o}_H,\ \mathcal{T}(\mathbf{a}_H),\ \mathcal{T}(\mathbf{V}_H)}_{\mathrm{chunk}\,H}\big).
\label{eq:sequence}
\end{equation}
Here, $\mathbf{S}_{\mathrm{cond}}$ contains the encoded visual history and tiled proprioception, with an additional observed-camera slot when available.
The backbone patchifies each slot into visual tokens and processes them with its existing attention and output head, with cross-attention to the instruction embeddings.
Slots occupy consecutive temporal positions in the rotary embedding, preserving the ordering of modalities within each chunk and of chunks across time.

\textbf{Temporal Block-Causal Attention.}
We apply a token-level block-causal mask from robot-data pretraining onward.
Let $\gamma(i)=0$ for a conditioning slot and $\gamma(i)=c$ for a slot in future chunk $c$.
A token of slot $i$ attends to a token of slot $i'$ if and only if $\gamma(i)\geq\gamma(i')$.
The conditioning slots form one bidirectional block that attends only to itself.
Each future chunk attends to the conditioning block, all preceding chunks, and all three modalities within its own chunk.
Within-chunk attention couples the visual, action, and value predictions, while temporal causality prevents later, noisier chunks from affecting earlier predictions.
This dependency structure supports appending a new noisy chunk without changing the context available to preceding chunks.

\begin{figure}[t]
\centering
\includegraphics[width=\textwidth]{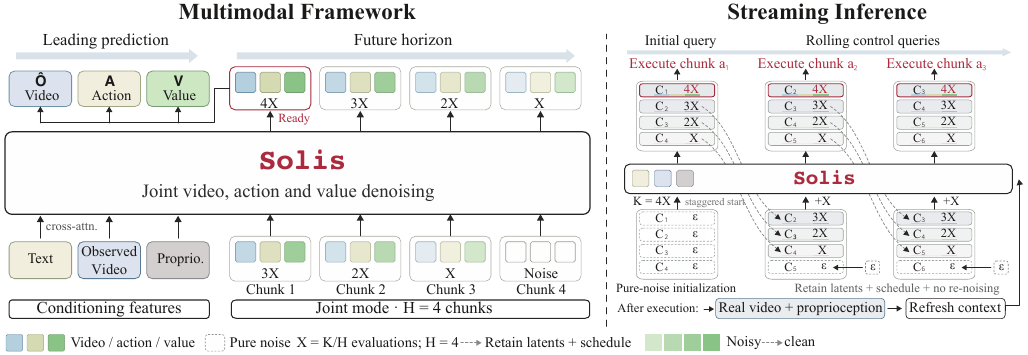}
\vspace{-1mm}
\caption{Rolling horizon across two control queries. After the clean leading chunk supplies actions, the remaining chunks persist at progressively increasing noise levels. The next observation refreshes the conditioning context. The retained chunks advance, and a new noisy chunk enters at the back.}
\label{fig:rolling}
\vspace{1mm}
\end{figure}

Each slot $i$ also receives a noise level $\sigma_i\in[0,1]$, where $i=1,\ldots,M$ and $M$ is the total number of slots.
The corresponding timestep $\tau_i=\tau_{\max}\sigma_i$ enters the backbone through its timestep embedding and adaptive normalization.
The same transformer thus handles chunks at different denoising stages.

\subsection{Streaming World Modeling with Closed-Loop Feedback}
\label{sec:method:streaming}
\label{sec:method:training}
\label{sec:method:inference}

To reuse joint predictions across control cycles, the model must refine partially denoised future chunks under updated observations.
We train with diffusion forcing and use rolling diffusion to retain these chunks as the robot acts and receives feedback.

\textbf{Diffusion Forcing Training.}
Following diffusion forcing \citep{chen2024diffusionforcing}, we independently sample a noise level $\sigma_c$ for each future chunk and share it among the visual, action, and value slots to be predicted in that chunk.
Together with temporal block-causal attention, this training procedure exposes the model to the unequal chunk noise levels used during rolling inference.
Both designs are used from robot-data pretraining onward.
Following flow matching \citep{lipman2023flow}, the noisy version of a target slot $i$ and its velocity target are
\begin{equation}
\mathbf{z}_i(\sigma_i)=(1-\sigma_i)\mathbf{z}_i+\sigma_i\boldsymbol{\epsilon}_i,
\qquad
\mathbf{u}_i=\boldsymbol{\epsilon}_i-\mathbf{z}_i,
\qquad
\boldsymbol{\epsilon}_i\sim\mathcal{N}(\mathbf{0},\mathbf{I}).
\label{eq:flow}
\end{equation}
The network $v_\theta$ maps the noisy sequence $\mathbf{S}(\boldsymbol{\sigma})$, timesteps $\boldsymbol{\tau}$, and instruction $l$ to per-slot velocities.

A conditioning mask selects which future modalities are supplied.
Given slots remain clean with $\tau_i=0$ and contribute no loss.
World-model mode fixes the action slots, policy mode fixes the value slots, and evaluator mode fixes both the visual and action slots.
Joint generation leaves all future modalities as prediction targets.
Observed visual history and proprioception are always conditioning inputs and receive noise augmentation during training.

Let $\mathcal{I}_o$, $\mathcal{I}_a$, and $\mathcal{I}_V$ denote the predicted visual, action, and value slots, excluding padded chunks beyond the demonstration.
The training objective averages the squared velocity error over the predicted slots of each modality:
\begin{equation}
\begin{aligned}
\mathcal{L}_\ast &=
\frac{1}{|\mathcal{I}_\ast|}
\sum_{i\in\mathcal{I}_\ast}\frac{1}{Chw}
\big\|v_\theta(\mathbf{S}(\boldsymbol{\sigma}),\boldsymbol{\tau},l)_i-\mathbf{u}_i\big\|_2^2,\\
\mathcal{L} &= \lambda_a\mathcal{L}_a+\lambda_o\mathcal{L}_o+\lambda_V\mathcal{L}_V,
\end{aligned}
\label{eq:loss}
\end{equation}
where $\ast\in\{o,a,V\}$ and $\lambda_a$, $\lambda_o$, and $\lambda_V$ weight the modality losses.
A modality with no prediction targets contributes zero loss, so evaluator mode uses only the value loss.
The noise distribution emphasizes high noise levels, where actions and values must be inferred from context.

\textbf{Rolling Diffusion Inference.}
At inference, rolling diffusion maintains future chunks at progressively increasing noise levels.
The leading chunk reaches a clean state and supplies executable actions while later chunks remain partially denoised (Figure~\ref{fig:rolling}).
The schedule follows pyramid sampling in diffusion forcing \citep{chen2024diffusionforcing} and its streaming use in Rolling Forcing \citep{rollingforcing2025}, applied here to the joint visual, action, and value trajectory.

For a decreasing noise schedule $\sigma^{(1)}=1,\ldots,\sigma^{(K+1)}=0$, we offset the denoising schedules of the $H$ future chunks by $L=K/H$ steps, with $K$ a multiple of $H$.
Each predicted slot $i$ retains its latent and schedule position $j_i$.
A network evaluation updates every active slot at its own noise level:
\begin{equation}
\mathbf{z}_i \leftarrow \mathbf{z}_i+
\big(\sigma^{(j_i+1)}-\sigma^{(j_i)}\big)
v_\theta(\mathbf{S}(\boldsymbol{\sigma}),\boldsymbol{\tau},l)_i,
\qquad j_i\leftarrow j_i+1.
\label{eq:euler}
\end{equation}
Clean slots and supplied conditioning variables remain fixed.
At the first query, all chunks begin as pure noise, and their denoising starts at successively delayed steps to establish the rolling schedule.
After $K$ network evaluations, the leading chunk is clean and the rest are partially denoised.

\textbf{Closed-Loop Feedback.}
After executing the leading action chunk, the sampler removes it, advances the retained chunks with their latents and schedule positions intact, and appends a new chunk initialized with pure noise.
New visual observations and proprioception replace the conditioning slots and condition the remaining denoising steps of the retained trajectory.
Generated frames remain future predictions and are never fed back as observed history.
The sampler then performs $L$ network evaluations to complete the next leading chunk and repeats this process throughout the episode.
Retained chunks are not re-noised, and the horizon resets only at episode boundaries.

After initialization, each executed chunk requires $K/H$ network evaluations, compared with $K$ when restarting the full denoising schedule at every query.
In steady operation, each chunk is refined under $H$ successive observations before execution.
This reduces the number of network evaluations between feedback updates while preserving intermediate predictions across control cycles.
The counts describe network evaluations rather than measured wall-clock latency.

Supplied future modalities remain fixed according to the conditional mode in Section~\ref{sec:method:problem}.
For the reported closed-loop experiments, no future modality is supplied, so the sampler jointly denoises visual, action, and value slots and reads out the leading actions for execution.
Standalone world-model and evaluator use fixes the supplied variables and predicts the rest without an execution loop.

\section{Experiments}
\label{sec:experiments}

\subsection{Experimental setup}
\label{sec:exp:setup}

\textbf{Pretraining Data.}
We pretrain on DROID \citep{khazatsky2024droid}, RoboMIND \citep{wu2024robomind}, and AgiBot World \citep{agibotworld2025} with weights 0.30, 0.30, and 0.40. DROID's two exterior views are separate sources at 0.15 each.

\textbf{Benchmarks.}
LIBERO \citep{liu2023libero} has four suites of 10 tasks each; we train on its 1,877 demonstrations, with a head and a wrist camera at $224\times224$. RoboTwin~2.0 \citep{chen2025robotwin2} is a 50-task bimanual benchmark. We train a single policy jointly on all 50 tasks, using 50 clean and 500 randomized demonstrations per task, for 27,500 demonstrations in total, as in \citet{motus2025, gigaworldpolicy2026, fact2026}. The model receives a head-camera and two wrist-camera views at $192\times256$. Actions on both benchmarks are absolute end-effector targets in the shared 20-D layout.

\textbf{Implementation Details.}
We build on Wan2.2-TI2V-5B \citep{wan2025}.
Its causal video autoencoder encodes the first frame of a clip separately and each subsequent group of four frames as one latent with $C=48$ channels and $16\times$ spatial downsampling.
For a $224\times224$ input, the latent spatial dimensions are $h\times w=14\times14$.
The diffusion transformer has 30 blocks, a hidden size of 3072, and 24 attention heads, with cross-attention to T5 instruction embeddings.
By default, closed-loop control maintains one rolling trajectory in joint mode and uses one network evaluation per policy update after initialization.
More implementation details are provided in Appendix~\ref{sec:app:implementation}.

\begin{table}[!t]
\setlength{\tabcolsep}{10pt}
\centering
\caption{Closed-loop success rate (\%) on the four LIBERO suites; Long denotes LIBERO-10. The Source column identifies the paper reporting each baseline. ``--'' denotes an unreported value. The middle block contains video-generation-based methods. \ours{} uses joint mode and 500 episodes per suite, with either 10 forward passes or one forward pass per policy update after initialization.}
\vspace{-3mm}
\label{tab:libero}
\small
\begin{tabular}{llccccc}
\toprule
Method & Source & Spatial & Object & Goal & Long & Avg. \\
\midrule
$\pi_0$ & \citet{flashwam2026} & 96.8 & 98.8 & 95.8 & 85.2 & 94.1 \\
$\pi_{0.5}$ & \citet{cosmospolicy2026} & 98.8 & 98.2 & 98 & 92.4 & 96.9 \\
OpenVLA-OFT & \citet{cosmospolicy2026} & 98.4 & 97.9 & 97.6 & 94.5 & 97.1 \\
X-VLA & \citet{flashwam2026} & 98.2 & 98.6 & 97.8 & 97.6 & 98.1 \\
\midrule
UVA & \citet{li2025uva} & -- & -- & -- & 90.0 & -- \\
mimic-video & \citet{mimicvideo2025} & 94.2 & 96.8 & 90.6 & -- & -- \\
Flash-WAM (1v/2a) & \citet{flashwam2026} & 97.0 & 92.8 & 96.4 & 98.0 & 95.7 \\
LingBot-VA & \citet{flashwam2026} & 98.5 & 99.8 & 98.0 & \textbf{98.3} & \textbf{98.6} \\
Fast-WAM & \citet{fastwam2026} & 98.2 & \textbf{100.0} & 97.0 & 95.2 & 97.6 \\
Fast-WAM-Joint & \citet{fastwam2026} & \textbf{99.6} & 99.4 & 98.2 & 96.8 & 98.5 \\
Cosmos Policy & \citet{cosmospolicy2026} & 98.1 & \textbf{100.0} & 98.2 & 97.6 & 98.5 \\
\midrule
\textbf{\ours{}}, 10 passes/update &  & 98.2 & 99.2 & \textbf{98.6} & 97.6 & 98.4 \\
\textbf{\ours{}}, 1 pass/update &  & 98.4 & 99.0 & 97.8 & 98.0 & 98.3 \\
\bottomrule
\end{tabular}
\end{table}

\subsection{Closed-loop control on LIBERO}
\label{sec:exp:libero}

Table~\ref{tab:libero} reports four LIBERO suites with 500 episodes per suite. Baseline values come from the cited sources rather than a common re-evaluation, and their evaluation protocols differ. Flash-WAM reports an average of 95.7\%, although its displayed suite rates average to 96.1\%; we retain its reported value. \ours{} obtains 98.2\%, 99.2\%, 98.6\%, and 97.6\% success on Spatial, Object, Goal, and LIBERO-10, respectively, for a 98.4\% average, within the 98.1\%--98.6\% range of the strongest listed baselines. Reducing the number of forward passes per policy update from 10 to one yields an average success rate of 98.3\%.

\begin{table}[t]
\centering
\setlength{\tabcolsep}{8.5pt}
\caption{Success rates (\%) on all 50 RoboTwin~2.0 tasks (100 episodes per task per setting). Source cites each baseline's reporting paper. Feedback denotes policy updates per second. \ours{} uses joint mode with rolling sampling, horizon $N=64$, and one network evaluation per policy update.}
\vspace{-3mm}
\label{tab:robotwin}
\small
\begin{tabular}{llcccc}
\toprule
Method & Source &
Paradigm &Clean & Rand. & Feedback (Hz) \\
\midrule
$\pi_0$ & \citet{lingbotva2026} &
VLA&
65.92 & 58.40 & -- \\
$\pi_{0.5}$ & \citet{lingbotva2026} &
VLA&
82.74 & 76.76 & -- \\
X-VLA & \citet{motus2025} &
VLA&
72.80 & 72.84 & -- \\
\midrule
GigaWorld-Policy & \citet{gigaworldpolicy2026}
&WAM
& 86.36 & 85.04 & 4.7 \\
Motus & \citet{motus2025} &
WAM&
88.66 & 87.02 & 0.8 \\
FACT & \citet{fact2026} & WAM&
86.34 & 84.92 & 2.6 \\
FACT w/ failure co-training & \citet{fact2026} & WAM&
88.36 & 86.56 & 2.6 \\
LingBot-VA & \citet{lingbotva2026} &
WAM&
\textbf{92.93} & 91.55 & -- \\
Fast-WAM & \citet{fastwam2026} &
WAM&
91.88 & \textbf{91.78} & 4.9 \\
\midrule
\textbf{\ours{}} (ours) &  & WAM& 88.94 & 87.60 & \textbf{9.1} \\
\bottomrule
\end{tabular}
\end{table}

\subsection{Bimanual control on RoboTwin 2.0}
\label{sec:exp:robotwin}

RoboTwin~2.0 tests transfer to bimanual control, with two arms, three cameras, and 16-D actions mapped to a unified 20-dimensional action representation, with the same architecture and pretrained weights as LIBERO. Table~\ref{tab:robotwin} reports results on all 50 RoboTwin~2.0 tasks, with 100 episodes per task in each setting. \ours{} uses a prediction horizon of $N=64$ and rolling sampling with one network evaluation per policy update, obtaining a new observation after every 16 executed actions. It achieves 88.94\% and 87.60\% success in clean and randomized scenes, respectively, outperforming the VLA baselines, GigaWorld-Policy, Motus, and both FACT variants.

\textbf{Inference speed.} On an NVIDIA RTX PRO 6000, each policy update takes approximately 110\,ms (9.1\,Hz), including VAE encoding and action denoising.

\subsection{Real-robot experiments}
\label{sec:exp:real}

\begin{figure}[t]
\centering
\begin{minipage}[c]{0.48\textwidth}
\centering
\includegraphics[width=\linewidth]{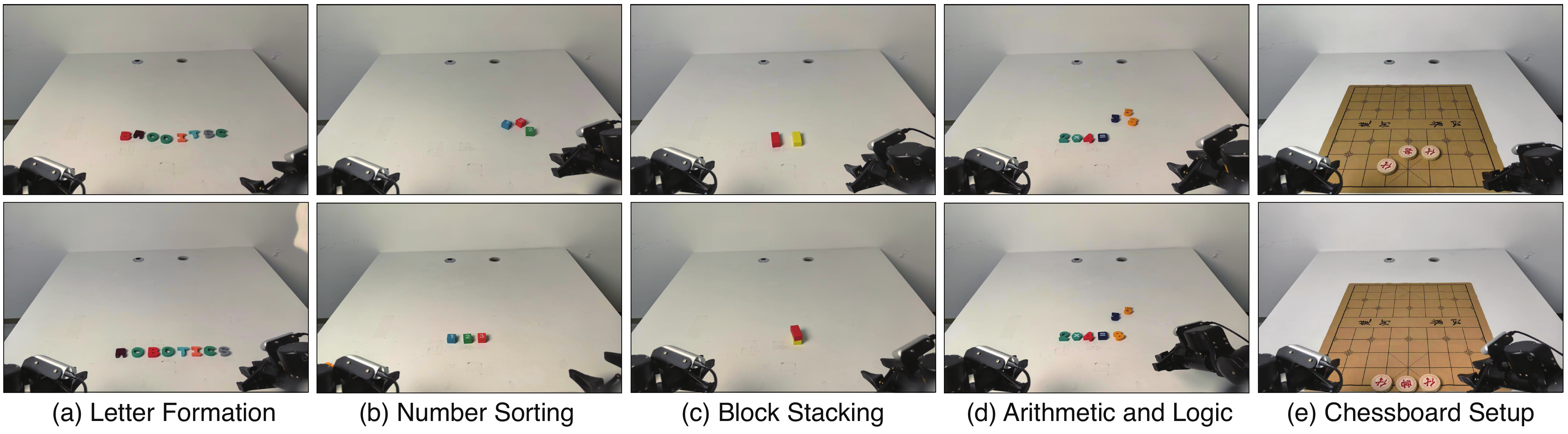}
\vspace{-2mm}
\caption{Five real-world tabletop manipulation tasks, shown from top to bottom at the start and at completion.}
\label{fig:real}
\end{minipage}\hfill
\begin{minipage}[c]{0.50\textwidth}
\centering
\captionof{table}{Real-robot success rate (\%), with successful trials in parentheses. Both methods use 30 trials per task with randomized object positions.}
\vspace{-3mm}
\label{tab:real}
\footnotesize
\setlength{\tabcolsep}{3pt}
\begin{tabular}{lcc}
\toprule
Task & $\pi_{0.5}$ & \textbf{\ours{}} \\
\midrule
Block stacking & 73.3 (22/30) & \textbf{80.0} (24/30) \\
Number sorting & 60.0 (18/30) & \textbf{63.3} (19/30) \\
Arithmetic and logic & 43.3 (13/30) & \textbf{73.3} (22/30) \\
Chessboard setup & 70.0 (21/30) & \textbf{93.3} (28/30) \\
Letter formation & \textbf{60.0} (18/30) & \textbf{60.0} (18/30) \\
\midrule
Avg. & 61.3 & \textbf{74.0} \\
\bottomrule
\end{tabular}
\end{minipage}
\end{figure}

We evaluate \ours{} and $\pi_{0.5}$ on five tasks using an AgileX Cobot Magic bimanual platform: block stacking, number sorting, arithmetic and logic, chessboard setup, and letter formation. Both methods use 30 trials per task with randomized object positions. \ours{} uses joint mode with rolling sampling and averages 74.0\% success, compared with 61.3\% for $\pi_{0.5}$, outperforming the baseline on four tasks and matching it on letter formation (Table~\ref{tab:real}). Figure~\ref{fig:real} shows all five tasks. Figure~\ref{fig:generation} (bottom) shows the frames the rolling sampler generated during one of the stacking trials next to the observed frames: the policy re-observes after every chunk of four actions, and its predicted frames track the observed reach, grasp, and release.

\subsection{Ablations and Analysis}
\label{sec:exp:ablation}

\textbf{Rolling horizon.} Table~\ref{tab:ablation} compares rolling and non-rolling sampling at the same average cost of one network evaluation per four executed actions. Rolling re-observes every four actions and uses one evaluation per policy update; non-rolling re-observes every 16 actions and uses four. Rolling refines each retained chunk under four successive observations, whereas non-rolling denoises the full horizon under one. The rolling sampler is 0.3 points higher on average and 2.0 points higher on LIBERO-10, the suite with the longest tasks.

\begin{table}[t]
\centering
\caption{Rolling versus non-rolling sampling on LIBERO with the checkpoint of Table~\ref{tab:libero}, joint mode, and 500 episodes per suite. Success rate (\%). Passes denotes network evaluations per policy update after initialization.}
\vspace{-3mm}
\label{tab:ablation}
\small
\setlength{\tabcolsep}{14pt}
\renewcommand{\arraystretch}{1.1}
\begin{tabular}{lcccccc}
\toprule
Sampler & Passes & Spatial & Object & Goal & Long & Avg. \\
\midrule
Rolling & 1 & 98.4 & 99.0 & \textbf{97.8} & \textbf{98.0} & \textbf{98.3} \\
Non-rolling & 4 & \textbf{99.0} & \textbf{99.2} & 97.6 & 96.0 & 98.0 \\
\bottomrule
\end{tabular}
\vspace{-3mm}
\end{table}

\textbf{Matched feedback and forward passes.} We compare rolling and non-rolling sampling using the same checkpoint and joint-generation mode within each benchmark, with matched feedback intervals, open-loop execution lengths, and forward passes per query. Both obtain a new observation after every four executed actions on LIBERO or 16 on RoboTwin and use one forward pass per query after initialization. Rolling retains partially denoised future chunks across queries and refines them under new observations; non-rolling generates the trajectory from fresh noise at each query and executes only its leading action chunk. Tables~\ref{tab:matched_libero} and~\ref{tab:matched_robotwin} report the settings and results. LIBERO results are averaged over four suites with 500 episodes per suite; RoboTwin results cover all 50 tasks with 100 clean and 100 randomized episodes per task.

\begin{table}[t]
\centering
\begin{minipage}[t]{0.48\textwidth}
\captionsetup{font=small,justification=raggedright,singlelinecheck=false,skip=4pt}
\caption{Matched-feedback sampling on LIBERO.}
\label{tab:matched_libero}
\end{minipage}\hfill
\begin{minipage}[t]{0.48\textwidth}
\captionsetup{font=small,justification=raggedright,singlelinecheck=false,skip=4pt}
\caption{Matched-feedback sampling on RoboTwin.}
\label{tab:matched_robotwin}
\end{minipage}
\par\nointerlineskip
\begin{minipage}[t]{0.48\textwidth}
\centering
\small
\setlength{\tabcolsep}{4pt}
\renewcommand{\arraystretch}{1.15}
\begin{tabular*}{\linewidth}[t]{@{\extracolsep{\fill}}lcc@{}}
\toprule
Sampler & Rolling & Non-rolling \\
\midrule
Trajectory reuse & Yes & No \\
Feedback interval & 4 & 4 \\
Open-loop length & 4 & 4 \\
Forward passes per query & 1 & 1 \\
\midrule
Success (\%) & \textbf{98.3} & 97.20 \\
\bottomrule
\end{tabular*}
\end{minipage}\hfill
\begin{minipage}[t]{0.48\textwidth}
\centering
\small
\setlength{\tabcolsep}{4pt}
\begin{tabular*}{\linewidth}[t]{@{\extracolsep{\fill}}lcc@{}}
\toprule
Sampler & Rolling & Non-rolling \\
\midrule
Trajectory reuse & Yes & No \\
Feedback interval & 16 & 16 \\
Open-loop length & 16 & 16 \\
Forward passes per query & 1 & 1 \\
\midrule
Clean (\%) & \textbf{88.94} & 86.98 \\
Randomized (\%) & \textbf{87.60} & 85.40 \\
\bottomrule
\end{tabular*}
\end{minipage}
\end{table}

With feedback intervals, open-loop execution lengths, and forward passes per query matched, rolling exceeds non-rolling by 1.10 percentage points on LIBERO, 1.96 points on RoboTwin clean, and 2.20 points on RoboTwin randomized.

\textbf{Conditioning mode.} Policy mode conditions on a target value trajectory and needs a nominal task length $T$ in \eqref{eq:value}. Joint mode generates the value slots with the frames and actions and needs no target. Table~\ref{tab:ablation_mode} compares the two using the Table~\ref{tab:libero} checkpoint, rolling sampling, and 500 episodes per suite. Policy mode averages 97.4\% with $T$ set to the longest demonstration of each task and 96.8\% with the median. With the longest $T$, it matches joint mode on Spatial and Goal but loses 2.4 points on LIBERO-10, whose tasks are the longest. With the median $T$, which is shorter than half of the demonstrations, the target reaches $-1$ before the task can be completed, the policy rushes or stalls, and the average drops further. Joint mode reaches 98.3\%, above both policy settings without needing $T$, so we use it for closed-loop evaluation of the full model.

\textbf{Ablation of prediction objectives.} Table~\ref{tab:training_ablation} compares three variants that share the same backbone and jointly pretrained initialization, with prediction objectives changed during fine-tuning. All are evaluated on LIBERO with rolling sampling. Adding future-frame prediction increases success from 91.65\% to 97.8\%, a gain of 6.15 percentage points. Adding value prediction further raises success to 98.3\%. The full model improves over action-only prediction by 6.65 points, showing that both future-frame and value prediction contribute to closed-loop control.

\subsection{World-model and value prediction}
\label{sec:exp:worldmodel}

\begin{figure}[t]
\centering
\includegraphics[width=0.9\textwidth]{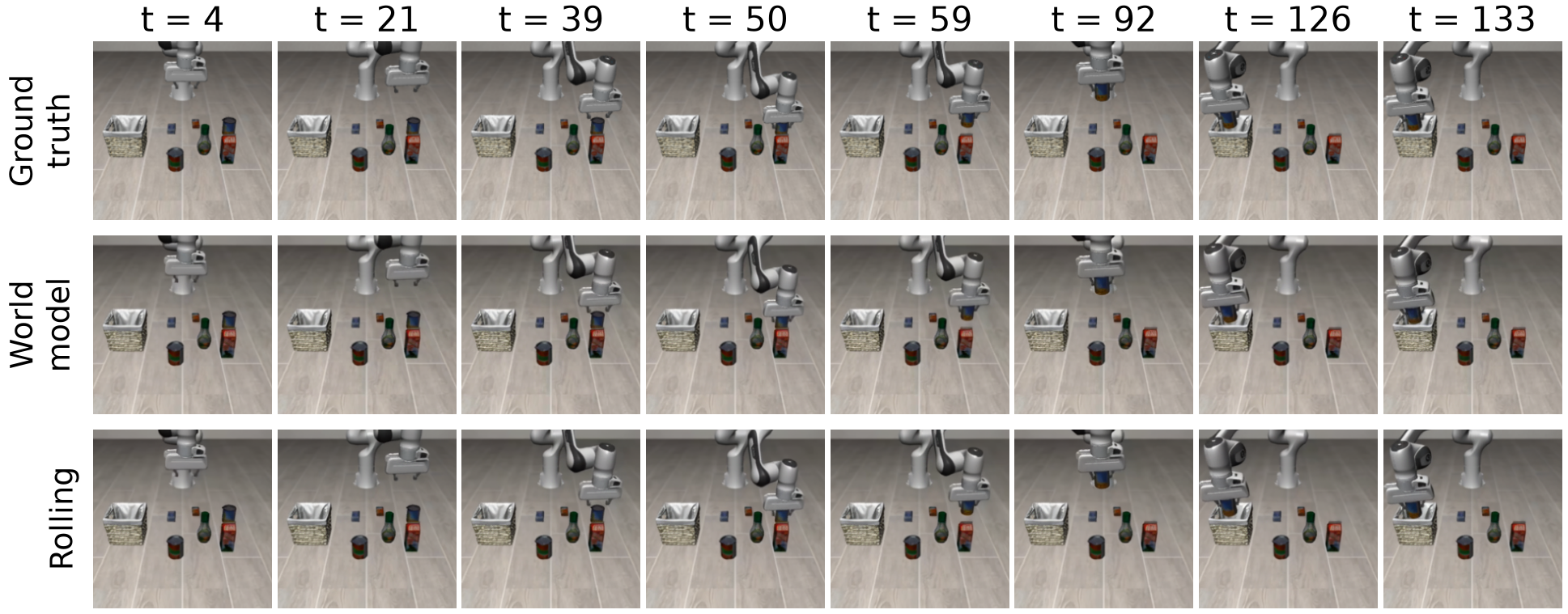}\\[2mm]
\includegraphics[width=0.9\textwidth]{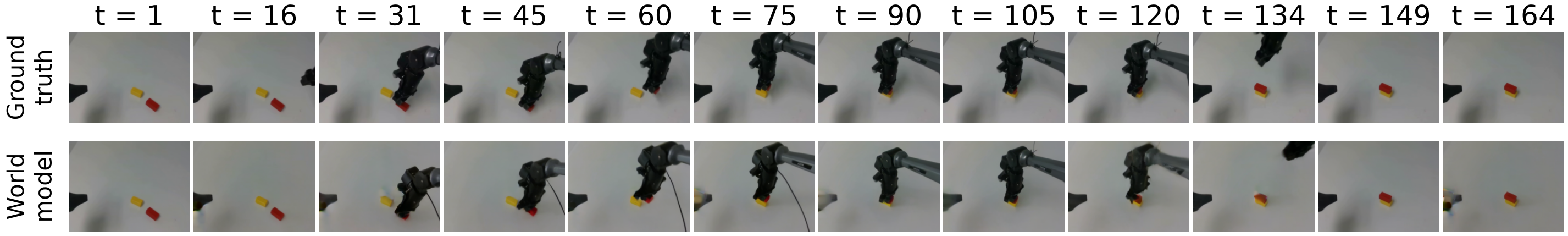}\\[2mm]
\includegraphics[width=0.9\textwidth]{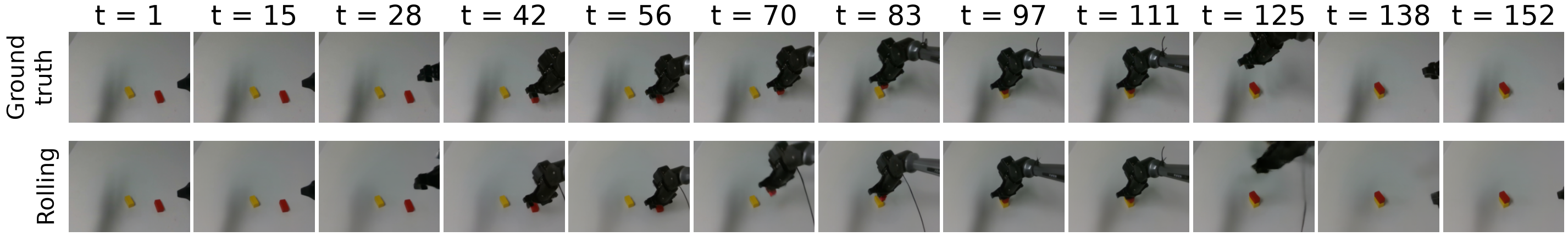}
\captionsetup{font=small}
\caption{\textbf{Generated frames.} Top: a held-out closed-loop LIBERO-Object episode (\emph{pick up the alphabet soup and place it in the basket}) at eight steps around the grasp and the release. Rows show the simulator frames, the world-model-mode prediction given the executed actions (one 16-frame pass per 16 steps, each anchored on the real observation), and the leading chunk of the rolling sampler during the closed-loop run. Middle: world-model mode on a stacking trajectory teleoperated on the real robot after training, at 12 evenly spaced steps (15\,Hz). Rows show the recorded frames and the prediction given the recorded actions (one 16-frame pass per 16 steps, each anchored on the recorded observation). Bottom: a closed-loop run of \ours{} on the real robot at 12 evenly spaced steps. Rows show the frames observed by the head camera and the leading chunk generated by the rolling sampler at the same steps, i.e., the outcome predicted one chunk ahead for the actions that the model then executed on the real robot during the run.}
\label{fig:generation}
\vspace{-3mm}
\end{figure}

\begin{table}[t]
\centering
\begin{minipage}[t]{0.51\textwidth}
\captionsetup{font=small,justification=raggedright,singlelinecheck=false,skip=4pt}
\caption{Joint and policy conditioning on LIBERO. Success rates (\%) are reported for each suite.}
\label{tab:ablation_mode}
\end{minipage}\hfill
\begin{minipage}[t]{0.47\textwidth}
\captionsetup{font=small,justification=raggedright,singlelinecheck=false,skip=4pt}
\caption{Prediction-objective ablations on LIBERO. Average success rate (\%).}
\label{tab:training_ablation}
\end{minipage}
\par\nointerlineskip
\begin{minipage}[t]{0.51\textwidth}
\centering
\small
\setlength{\tabcolsep}{2pt}
\renewcommand{\arraystretch}{1.1}
\begin{tabular*}{\linewidth}[t]{@{\extracolsep{\fill}}lccccc@{}}
\toprule
\vphantom{\shortstack{Future\\frames}}Mode & Spatial & Object & Goal & Long & Avg. \\
\midrule
Joint (Table~\ref{tab:libero}) & 98.4 & \textbf{99.0} & \textbf{97.8} & \textbf{98.0} & \textbf{98.3} \\
Policy, $T$ = longest & \textbf{99.0} & 98.0 & 97.2 & 95.6 & 97.4 \\
Policy, $T$ = median & 98.2 & 97.8 & 95.0 & 96.4 & 96.8 \\
\bottomrule
\end{tabular*}
\end{minipage}\hfill
\begin{minipage}[t]{0.47\textwidth}
\centering
\small
\setlength{\tabcolsep}{2pt}
\renewcommand{\arraystretch}{1.1}
\begin{tabular*}{\linewidth}[t]{@{\extracolsep{\fill}}lccc@{}}
\toprule
Variant & \shortstack{Future\\frames} & Value & Avg. (\%) \\
\midrule
Action only & No & No & 91.65 \\
Action + future frames & Yes & No & 97.8 \\
Full model & Yes & Yes & \textbf{98.3} \\
\bottomrule
\end{tabular*}
\end{minipage}
\end{table}

Table~\ref{tab:worldmodel} evaluates the generated frames and values on 400 windows from 80 held-out closed-loop episodes, 2 per task. Figure~\ref{fig:generation} shows generated frames on a LIBERO-Object episode, on a teleoperated real-robot trajectory in world-model mode, and during a closed-loop real-robot run with the rolling sampler. In world-model mode, the model receives four observed frames and the 16 executed actions and predicts the 16 future frames and values, denoising the four chunks together in $K=40$ steps. Frame metrics are computed against the simulator frames after the policy's preprocessing. Given the executed actions, the PSNR is 35.7\,dB on the first chunk and 33.6\,dB over all 16 frames, with SSIM 0.971 and 0.960; the error grows with the horizon, as expected for a 1.6\,s prediction of a moving arm, but the fourth chunk is still at 32.3\,dB. The rolling-sampler row evaluates, in closed loop, the leading chunk whose actions the robot executed; it gives 35.6\,dB and SSIM 0.972, in line with the first chunk above, so carrying a chunk across queries does not degrade its frames. The last column measures the value read-out against the demonstration-derived label of \eqref{eq:value}, with the episode length as $T$, on successful episodes. In world-model mode the mean absolute error is 0.096 on the first chunk and 0.106 over the horizon, on a label range of 2, and the rolling sampler's leading chunk in closed loop is at 0.091. The value slot tracks task progress from the frames and actions alone, making the joint-mode read-out usable as a progress estimate.

Figure~\ref{fig:generation} illustrates the two ways of generating frames. On the LIBERO-Object episode, both the world-model-mode prediction and the leading chunk of the rolling sampler match the simulator frames at the grasp and the release. The teleoperated real-robot trajectory was recorded after training and is not part of the fine-tuning data; in world-model mode, the frames follow the recorded actions: the arm reaches, closes the gripper on the red block, and places it on the yellow block at the same steps as in the recording, and the stacked blocks remain at the end, while fine details such as the exact block position drift at the later steps of a 16-frame window. In the closed-loop run, the rolling sampler generates each leading chunk together with the actions the robot then executes, so its frames predict the outcome of the policy's own motion; they track the observed frames through the reach, the grasp, the stacking, and the retreat, occasionally leading the observation by a few frames as the arm enters the view. The same slots therefore serve as an action-conditioned simulator when actions are supplied and as a preview of the policy's own intended motion when they are not.

\textbf{Value during unsuccessful execution.} In failed RoboTwin rollouts, value rises during grasp retries in RGB block ordering and falls as the green block is lifted, transported, and released; in bottle disposal, it remains on a local plateau during repeated unsuccessful grasps. These responses show that predicted value can reflect local stagnation, repeated attempts, and renewed progress (Appendix~\ref{sec:app:value}).

\textbf{Value-guided action selection.} With rolling sampling, selecting action candidates using jointly predicted values improves success on RoboTwin \texttt{handover\_block} from 57\% to 75\% in the clean setting and from 52\% to 71\% in the randomized setting. Appendix~\ref{sec:app:value_guided} provides the candidate-generation and selection procedure and the evaluation details.

\begin{table}[t]

\setlength{\tabcolsep}{15pt}
\centering
\caption{Future-frame and value prediction on LIBERO with the Table~\ref{tab:libero} checkpoint.}
\vspace{-3mm}
\label{tab:worldmodel}
\small
\begin{tabular}{lcccc}
\toprule
& PSNR $\uparrow$ & SSIM $\uparrow$ & LPIPS $\downarrow$ & Value MAE $\downarrow$ \\
\midrule
\multicolumn{5}{l}{\textit{World-model mode}} \\
\quad Chunk 1 (frames 1--4) & 35.7 & 0.971 & 0.018 & 0.096 \\
\quad Chunk 2 (frames 5--8) & 33.5 & 0.961 & 0.023 & 0.102 \\
\quad Chunk 3 (frames 9--12) & 32.7 & 0.956 & 0.025 & 0.109 \\
\quad Chunk 4 (frames 13--16) & 32.3 & 0.954 & 0.027 & 0.116 \\
\quad All 16 frames & 33.6 & 0.960 & 0.023 & 0.106 \\
\midrule
\multicolumn{5}{l}{\textit{Rolling sampler, closed loop}} \\
\quad Leading chunk & 35.6 & 0.972 & 0.018 & 0.091 \\
\bottomrule
\end{tabular}
\vspace{-4mm}
\end{table}

\section{Conclusion and Discussions}
\label{sec:conclusion}

\ours{} treats future observations, actions, and a task-progress-derived value signal as one trajectory generated by a pretrained video diffusion transformer. Conditioning masks give that trajectory its roles: with actions supplied, the model is a world model; with a target value trajectory, a policy; with nothing supplied, a joint generator of frames, actions, and values. Temporal block-causal attention and chunk-wise noise levels during training let a rolling sampler keep partially denoised chunks across control cycles and refresh them with every new observation, so the policy re-observes after each chunk of four actions on LIBERO or 16 actions on RoboTwin, using one network evaluation per policy update.

\textbf{Limitations and Future Work}. The value label is a proxy derived from demonstration length rather than a learned return, and the evaluator mode has not yet been used to select among candidate trajectories at test time. Generalization to unseen instructions is untested. Sampling remains sequential: with a 5B backbone, one policy update takes about 0.25\,s on the real robot. Since rolling sampling achieves comparable LIBERO performance with one or ten network evaluations per policy update, few-step or distilled samplers should raise the control rate. Frame prediction degrades with the horizon and under distribution shift, and the benefit of the rolling horizon concentrates on long-horizon tasks. Scaling real-robot data, failure-aware training, and test-time planning with the world-model and evaluator modes are natural next steps toward faster and more reliable closed-loop control.

\section*{AI Use Statement}
In this work, we have not used generative AI tools for any tasks with required disclosure, and all such tasks are not applicable to this work. We used generative AI tools only to polish the writing of parts of the manuscript. The authors reviewed all AI-assisted edits to ensure that they preserve the intended technical meaning and contain no unsupported claims. We take responsibility for the final content of this work, including text, claims, or artifacts produced with the aid of generative AI.

\section*{Reproducibility Statement}
For reproducibility, the main paper and Appendices~\ref{sec:app:implementation}, \ref{sec:app:robotwin}, and \ref{sec:app:real} detail our methodology and implementation. We will release the complete source code and model weights.

\clearpage
\appendix
\section{Implementation Details}
\label{sec:app:implementation}

\textbf{Trajectory Configuration.}
The observation history contains $P=4$ frames, including the current frame.
We use $H=4$ future chunks: $N=16$ with $n=4$ steps per chunk for LIBERO, and $N=64$ with $n=16$ steps per chunk for RoboTwin. The following slot counts describe the $N=16$ configuration.
Including the initial blank frame, the primary video clip has 21 frames.
The latent sequence has 15 slots for a single camera and 16 when an observed wrist-camera latent is included.
At $224\times224$ input resolution, the backbone divides each latent slot into $2\times2$ patches, yielding 49 tokens per slot and 735 tokens for the single-camera sequence.

\textbf{Slot Encoding.}
For the $N=16$ configuration, we encode $[\mathbf{o}_{\emptyset},\mathbf{o}_{t-P+1:t},\mathbf{o}_{t+1:t+N}]$ as one clip, where $\mathbf{o}_{\emptyset}$ is a blank frame.
The blank frame occupies the initial position of the causal autoencoder, aligning the observed history and future chunks with its temporal groups.
The observed history maps to one latent $\mathbf{z}_{\mathrm{obs}}$, and each future chunk maps to one latent $\mathbf{z}^{o}_c$.
The blank latent $\mathbf{z}_{\emptyset}$ remains in the sequence.
When a wrist camera is available, we separately encode $[\mathbf{o}_{\emptyset},\mathbf{o}^{\mathrm{w}}_{t-P+1:t}]$, discard its blank latent, and retain its observed-history latent $\mathbf{z}_{\mathrm{w}}$.
The conditioning block is $\mathbf{S}_{\mathrm{cond}}=(\mathbf{z}_{\emptyset},\mathbf{z}_{\mathrm{obs}},\mathcal{T}(\mathbf{q}_t),[\mathbf{z}_{\mathrm{w}}])$, with the wrist slot included when available.
For a vector $\mathbf{x}\in\mathbb{R}^d$ with $d\leq Chw$, $\mathcal{T}$ repeats the flattened vector to fill a $C\times h\times w$ slot and truncates the final copy.
The read-out operator $\mathcal{R}$ averages the $\lfloor Chw/d\rfloor$ complete copies, giving $\mathcal{R}(\mathcal{T}(\mathbf{x}))=\mathbf{x}$.

\textbf{Action Representation.}
All embodiments share a 20-dimensional layout with one 10-dimensional block per arm, comprising end-effector position (3), a 6D rotation (6), and a gripper command (1).
The block for an absent arm is zero-filled, and actions are normalized to $[-1,1]$.
A four-action chunk is an 80-dimensional vector, so a $48\times14\times14$ action slot holds 117 complete copies.

\textbf{Value Targets.}
A demonstration contains $T$ frames indexed by $k=0,\ldots,T-1$.
For $T>1$, we assign each frame the scalar target
\begin{equation}
V_k = 2\,\frac{T-k-1}{T-1} - 1 \in [-1,1].
\label{eq:value}
\end{equation}
This target uses the fraction of the demonstration remaining as a proxy for task progress and assumes steady progress.
It decreases from $V_0=1$ to $V_{T-1}=-1$, so higher values indicate more work remaining.
The target requires no reward function and does not represent a reward-based return.
For policy-mode inference, we set $T$ to the longest demonstration or successful rollout of the task and clamp $k$ to $T-1$ when execution exceeds this nominal length.

\textbf{Diffusion Configuration.}
We use $\tau_{\max}=1000$ for the timestep embedding and sample $\eta$ from a uniform grid of 1000 levels on $(0,1]$ with shift parameter $s=5$.
The shifted noise level is $\sigma=s\eta/(1+(s-1)\eta)$.
Timestep embeddings are computed per token and feed the adaptive normalization in every transformer block and the output head.
Conditioning slots remain clean with probability $p_{\mathrm{clean}}=0.5$.
Otherwise, their noise levels are sampled from $\mathcal{U}(0,\sigma_{\max})$, with $\sigma_{\max}=0.3$ during pretraining and $0.1$ during fine-tuning.
This augmentation is applied independently to observed visual and proprioception slots, which never contribute to the loss.
The blank slot always remains clean.
The conditioning mask is not a separate network input, as supplied future slots are represented by clean latents with zero timesteps.
The loss coefficients in ~\eqref{eq:loss} are $\lambda_a=2$ and $\lambda_o=\lambda_V=1$.
Pretraining samples the three conditional modes uniformly.

\textbf{Training.} All stages use $8\times$ A800 80GB GPUs. Tables~\ref{tab:training_cost} and~\ref{tab:training_config} report the training cost and input and optimization settings. We optimize all transformer parameters with AdamW ($\beta_1=0.9$, $\beta_2=0.95$, weight decay 0.01), using bfloat16 and activation checkpointing, while keeping the autoencoder frozen. Global batch size counts samples per optimizer update across eight GPUs and two gradient-accumulation steps; the per-GPU microbatch sizes are 4 for pretraining, 64 for LIBERO, and 24 for RoboTwin. All three stages use 1,000 steps of linear warmup followed by linear learning-rate decay, with a minimum multiplier of 0.1.

\begin{table}[htbp]
\centering
\caption{Training cost for pretraining and benchmark fine-tuning.}
\label{tab:training_cost}
\small
\setlength{\tabcolsep}{7pt}
\begin{tabular}{lrrr}
\toprule
Stage & \shortstack{Optimizer\\steps} & \shortstack{Approx. training\\time (days)} & \shortstack{Approx.\\GPU-hours} \\
\midrule
Pretraining & 500,000 & 14.4 & 2,756 \\
LIBERO fine-tuning & 18,000 & 9.3 & 1,782 \\
RoboTwin fine-tuning (50 tasks) & 32,000 & 13.2 & 2,534 \\
\bottomrule
\end{tabular}
\end{table}

\begin{table}[htbp]
\centering
\caption{Input and optimization settings for each training stage.}
\label{tab:training_config}
\small
\setlength{\tabcolsep}{4pt}
\begin{tabular}{lcccc}
\toprule
Stage & \shortstack{Resolution\\($H\times W$)} & \shortstack{Prediction\\horizon $N$} & \shortstack{Global\\batch size} & \shortstack{Peak learning\\rate} \\
\midrule
Pretraining & $224\times224$ & 16 & 64 & $5\times10^{-5}$ \\
LIBERO fine-tuning & $224\times224$ & 16 & 1,024 & $5\times10^{-5}$ \\
RoboTwin fine-tuning (50 tasks) & $192\times256$ & 64 & 384 & $5\times10^{-5}$ \\
\bottomrule
\end{tabular}
\end{table}

Fine-tuning samples world-model, joint, and policy modes with probabilities 0.3, 0.4, and 0.3, respectively.

\textbf{Sampling Configuration.}
Unless stated otherwise, closed-loop evaluations use joint mode and rolling sampling with $H=4$ and $K=4$ as described in Section~\ref{sec:method:inference}. The sampler uses four network evaluations for the first policy update and one per subsequent policy update. The configuration with ten network evaluations per policy update in Table~\ref{tab:libero} corresponds to $K=40$.
Each policy update executes the leading action chunk---four actions on LIBERO and 16 on the 50-task RoboTwin benchmark---and then refills the conditioning slots with the new observations.

\textbf{Rolling Schedule.}
The discrete levels are $\sigma^{(j)}=s\eta_j/(1+(s-1)\eta_j)$, where $\eta_j=1-(j-1)/K$ for $j=1,\ldots,K+1$.
At initialization, each chunk begins at schedule position $j=1$.
Chunk $c$ is held at pure noise with zero update for $(c-1)L$ evaluations, where $L=K/H$, and then advances one schedule step per evaluation.
After $K$ evaluations, chunk 1 is clean and chunks $2,\ldots,H$ are $L,2L,\ldots,(H-1)L$ steps behind it.
After execution and a horizon shift, the next leading chunk advances from position $K-L+1$ to $K+1$ over $L$ evaluations.
Each evaluation is a full forward pass under the block-causal mask, without a key-value cache.
Clean slots receive no updates, and the sampler restores conditioning slots to their supplied values after each step.
At the start of an episode, the initial observation is repeated to fill the history buffer.
For standalone world-model sampling, all action slots are fixed while visual and value slots are denoised together over $K$ steps with a common schedule.
The autoencoder decoder converts predicted visual slots to frames.
Policy-mode targets follow \eqref{eq:value}; evaluator mode fixes visual and action slots and denoises only values.

\textbf{Evaluation Protocol.}
On LIBERO we run 50 episodes per task, 500 per suite and 2,000 per full evaluation, with step limits of 220, 280, 300, and 520 for Spatial, Object, Goal, and LIBERO-10. On the full RoboTwin benchmark, we run 100 episodes per task in each setting, totaling 5,000 clean and 5,000 randomized episodes. We report success rate in percent, from one policy server per suite on one GPU, with evaluation seed 0 unless stated.

\section{Additional RoboTwin 2.0 Results}
\label{sec:app:robotwin}

Table~\ref{tab:robotwin_tasks} gives the per-task results for all 50 RoboTwin~2.0 tasks reported in Table~\ref{tab:robotwin}. \ours{} is trained jointly on all 50 tasks with 27,500 demonstrations and evaluated in joint mode with rolling sampling, a prediction horizon of $N=64$, and one network evaluation per policy update. Each task is evaluated over 100 clean and 100 randomized episodes.

Baseline values are taken from the per-task tables of the cited papers: $\pi_0$, $\pi_{0.5}$, and LingBot-VA from Table~S1 of \citet{lingbotva2026}; X-VLA and Motus from Table~14 of \citet{motus2025}; GigaWorld-Policy from Table~8 of \citet{gigaworldpolicy2026}; FACT and its failure co-training variant from Table~6 of \citet{fact2026}; and Fast-WAM from Table~3 of \citet{fastwam2026}.

\begin{table}[t]
\centering
\caption{Per-task success (\%) on all 50 RoboTwin~2.0 tasks (clean/randomized). GW-P: GigaWorld-Policy; FACT+f: FACT with failure co-training; LB-VA: LingBot-VA; F-WAM: Fast-WAM.}
\label{tab:robotwin_tasks}
\scriptsize
\setlength{\tabcolsep}{1.5pt}
\begin{tabular*}{\textwidth}{@{\extracolsep{\fill}}lcccccccccc@{}}
\toprule
Task & $\pi_0$ & $\pi_{0.5}$ & X-VLA & Motus & GW-P & FACT & FACT+f & LB-VA & F-WAM & \textbf{\ours{}} \\
\midrule
\texttt{adjust\_bottle} & 99/95 & \textbf{100}/99 & \textbf{100}/99 & 89/93 & \textbf{100}/\textbf{100} & 99/98 & 99/98 & 90/94 & \textbf{100}/\textbf{100} & \textbf{100}/\textbf{100} \\
\texttt{beat\_block\_hammer} & 79/84 & 96/93 & 92/88 & 95/88 & 86/86 & 75/80 & 81/80 & 96/\textbf{98} & \textbf{99}/97 & 94/90 \\
\texttt{blocks\_ranking\_rgb} & 80/63 & 92/85 & 83/83 & 99/97 & 92/96 & 96/92 & 94/93 & 99/98 & \textbf{100}/\textbf{100} & 89/95 \\
\texttt{blocks\_ranking\_size} & 14/5 & 49/26 & 67/74 & 75/63 & 44/48 & 60/50 & 64/57 & \textbf{94}/96 & \textbf{94}/\textbf{98} & 70/62 \\
\texttt{click\_alarmclock} & 77/68 & 98/89 & 99/99 & \textbf{100}/\textbf{100} & \textbf{100}/\textbf{100} & 89/92 & 79/89 & 99/\textbf{100} & \textbf{100}/\textbf{100} & 99/99 \\
\texttt{click\_bell} & 71/48 & 99/66 & \textbf{100}/\textbf{100} & \textbf{100}/\textbf{100} & \textbf{100}/\textbf{100} & 93/91 & 80/90 & \textbf{100}/\textbf{100} & \textbf{100}/\textbf{100} & \textbf{100}/\textbf{100} \\
\texttt{dump\_bin\_bigbin} & 88/83 & 92/97 & 79/77 & 95/91 & 92/\textbf{100} & \textbf{97}/95 & 96/\textbf{100} & 89/96 & \textbf{97}/96 & 95/96 \\
\texttt{grab\_roller} & 98/94 & \textbf{100}/\textbf{100} & \textbf{100}/\textbf{100} & \textbf{100}/\textbf{100} & \textbf{100}/\textbf{100} & \textbf{100}/\textbf{100} & \textbf{100}/\textbf{100} & \textbf{100}/\textbf{100} & \textbf{100}/\textbf{100} & \textbf{100}/99 \\
\texttt{handover\_block} & 47/31 & 66/57 & 73/37 & 86/73 & 80/80 & 65/62 & 84/72 & \textbf{99}/78 & 95/\textbf{81} & 57/52 \\
\texttt{handover\_mic} & 97/97 & 98/97 & 0/0 & 78/63 & 72/72 & 99/\textbf{100} & \textbf{100}/99 & 94/96 & 99/\textbf{100} & 98/96 \\
\texttt{hanging\_mug} & 14/11 & 18/17 & 23/27 & 38/38 & 16/12 & 36/45 & 36/49 & 40/28 & \textbf{58}/\textbf{62} & 38/30 \\
\texttt{lift\_pot} & 80/72 & 96/85 & 99/\textbf{100} & 96/99 & 98/98 & 99/\textbf{100} & \textbf{100}/99 & \textbf{100}/99 & \textbf{100}/\textbf{100} & \textbf{100}/96 \\
\texttt{move\_can\_pot} & 68/48 & 51/55 & 89/86 & 34/74 & 76/78 & 80/86 & 80/90 & \textbf{94}/\textbf{97} & 90/88 & 86/94 \\
\texttt{move\_pillbottle\_pad} & 67/46 & 84/61 & 73/71 & 93/96 & 90/90 & 94/91 & 97/97 & 99/\textbf{99} & \textbf{100}/\textbf{99} & 98/\textbf{99} \\
\texttt{move\_playingcard\_away} & 74/65 & 96/84 & 93/98 & \textbf{100}/96 & 78/72 & \textbf{100}/97 & \textbf{100}/\textbf{100} & \textbf{100}/99 & \textbf{100}/\textbf{100} & 98/99 \\
\texttt{move\_stapler\_pad} & 41/24 & 56/42 & 78/73 & 83/\textbf{85} & \textbf{92}/82 & 54/50 & 62/50 & 91/79 & 77/64 & 81/80 \\
\texttt{open\_laptop} & 71/81 & 90/96 & 93/\textbf{100} & 95/91 & 96/98 & 98/97 & 98/\textbf{100} & 92/94 & 98/\textbf{100} & \textbf{99}/98 \\
\texttt{open\_microwave} & 4/32 & 34/77 & 79/71 & 95/91 & 74/66 & 91/95 & \textbf{98}/\textbf{98} & 82/86 & 62/45 & 94/91 \\
\texttt{pick\_diverse\_bottles} & 69/31 & 81/71 & 58/36 & \textbf{90}/\textbf{91} & 82/70 & 65/58 & 79/67 & 89/82 & 80/85 & 79/80 \\
\texttt{pick\_dual\_bottles} & 59/37 & 93/63 & 47/36 & 96/90 & 86/86 & 87/74 & 97/83 & \textbf{100}/\textbf{99} & \textbf{100}/96 & 82/87 \\
\texttt{place\_a2b\_left} & 43/47 & 87/82 & 48/49 & 88/79 & 94/88 & 92/89 & 95/89 & \textbf{97}/\textbf{93} & 95/\textbf{93} & 84/74 \\
\texttt{place\_a2b\_right} & 39/34 & 87/84 & 36/36 & 91/87 & 90/92 & 90/90 & 93/93 & \textbf{97}/95 & 93/\textbf{99} & 83/80 \\
\texttt{place\_bread\_basket} & 62/46 & 77/64 & 81/71 & 91/94 & 82/82 & 84/80 & 85/74 & \textbf{97}/\textbf{95} & 91/93 & 94/92 \\
\texttt{place\_bread\_skillet} & 66/49 & 85/66 & 77/67 & 86/83 & 94/90 & 86/81 & 84/81 & \textbf{95}/90 & 90/\textbf{93} & 92/84 \\
\texttt{place\_burger\_fries} & 81/76 & 94/87 & 94/94 & \textbf{98}/98 & \textbf{98}/96 & \textbf{98}/97 & \textbf{98}/95 & 97/95 & 96/\textbf{99} & 96/95 \\
\texttt{place\_can\_basket} & 55/46 & 62/62 & 49/52 & 81/76 & 78/74 & 85/69 & \textbf{87}/71 & 81/\textbf{84} & 71/69 & 86/78 \\
\texttt{place\_cans\_plasticbox} & 63/45 & 94/84 & 97/98 & 98/94 & \textbf{100}/\textbf{100} & 99/97 & 99/\textbf{100} & \textbf{100}/99 & 99/96 & 98/\textbf{100} \\
\texttt{place\_container\_plate} & 97/92 & 99/95 & 97/95 & 98/99 & 98/96 & 96/98 & \textbf{100}/98 & 99/97 & 96/\textbf{100} & 96/97 \\
\texttt{place\_dual\_shoes} & 59/51 & 75/75 & 79/88 & 93/87 & \textbf{96}/84 & 83/85 & 85/80 & 94/89 & 94/88 & 95/\textbf{92} \\
\texttt{place\_empty\_cup} & 91/85 & \textbf{100}/99 & \textbf{100}/98 & 99/98 & 90/90 & 99/\textbf{100} & \textbf{100}/\textbf{100} & \textbf{100}/\textbf{100} & \textbf{100}/\textbf{100} & 99/\textbf{100} \\
\texttt{place\_fan} & 66/71 & 87/85 & 80/75 & 91/87 & 92/94 & 87/88 & 95/87 & \textbf{99}/93 & 96/\textbf{96} & 91/90 \\
\texttt{place\_mouse\_pad} & 20/20 & 60/39 & 70/70 & 66/68 & 88/90 & 69/77 & 86/82 & \textbf{93}/\textbf{96} & 83/89 & 89/92 \\
\texttt{place\_object\_basket} & 67/70 & 80/76 & 44/39 & 81/87 & 90/\textbf{92} & 90/81 & 88/86 & \textbf{91}/88 & 89/88 & 83/88 \\
\texttt{place\_object\_scale} & 57/52 & 86/80 & 52/74 & 88/85 & 88/80 & 81/80 & 84/84 & \textbf{96}/95 & 90/\textbf{97} & 90/92 \\
\texttt{place\_object\_stand} & 82/68 & 91/85 & 86/88 & 98/97 & \textbf{100}/\textbf{98} & 96/94 & 98/94 & 99/96 & 90/94 & 94/91 \\
\texttt{place\_phone\_stand} & 49/53 & 81/81 & 88/87 & 87/86 & 82/72 & 89/95 & 90/91 & \textbf{97}/97 & \textbf{97}/\textbf{99} & 91/93 \\
\texttt{place\_shoe} & 76/76 & 92/93 & 96/95 & \textbf{99}/97 & 98/96 & \textbf{99}/\textbf{99} & 98/98 & 98/98 & 96/\textbf{99} & 96/98 \\
\texttt{press\_stapler} & 44/37 & 87/83 & 92/\textbf{98} & 93/\textbf{98} & \textbf{96}/96 & 84/73 & 82/79 & 85/82 & 90/97 & 93/86 \\
\texttt{put\_bottles\_dustbin} & 65/56 & 84/79 & 74/77 & 81/79 & 72/70 & 73/81 & 83/88 & 87/\textbf{91} & \textbf{95}/90 & 94/87 \\
\texttt{put\_object\_cabinet} & 73/60 & 80/79 & 46/48 & 88/71 & 74/74 & \textbf{94}/85 & 89/82 & 85/87 & \textbf{94}/\textbf{89} & 84/71 \\
\texttt{rotate\_qrcode} & 74/70 & 89/87 & 34/33 & 89/73 & 90/84 & 79/82 & 81/84 & \textbf{96}/\textbf{91} & 93/89 & 87/90 \\
\texttt{scan\_object} & 55/42 & 72/65 & 14/36 & 67/66 & 60/64 & 87/77 & 86/80 & \textbf{96}/91 & 89/\textbf{92} & 95/\textbf{92} \\
\texttt{shake\_bottle} & 94/91 & 99/97 & 99/\textbf{100} & \textbf{100}/97 & \textbf{100}/\textbf{100} & \textbf{100}/99 & \textbf{100}/97 & \textbf{100}/97 & \textbf{100}/\textbf{100} & \textbf{100}/99 \\
\texttt{shake\_bottle\_horizontally} & 98/92 & 99/99 & \textbf{100}/\textbf{100} & \textbf{100}/98 & \textbf{100}/98 & \textbf{100}/99 & \textbf{100}/98 & \textbf{100}/99 & \textbf{100}/\textbf{100} & \textbf{100}/99 \\
\texttt{stack\_blocks\_three} & 72/52 & 91/76 & 6/10 & 91/95 & 70/78 & 88/91 & 96/94 & \textbf{99}/\textbf{98} & 95/97 & 98/97 \\
\texttt{stack\_blocks\_two} & 93/79 & 97/\textbf{100} & 92/87 & \textbf{100}/98 & \textbf{100}/94 & 95/97 & \textbf{100}/95 & \textbf{100}/98 & \textbf{100}/\textbf{100} & \textbf{100}/\textbf{100} \\
\texttt{stack\_bowls\_three} & 77/75 & 77/71 & 76/86 & 79/\textbf{87} & 70/72 & 82/75 & 79/77 & \textbf{86}/83 & 80/81 & 78/71 \\
\texttt{stack\_bowls\_two} & 94/95 & 95/96 & 96/93 & \textbf{98}/\textbf{98} & 96/92 & 97/93 & 94/93 & 94/\textbf{98} & 92/\textbf{98} & 93/96 \\
\texttt{stamp\_seal} & 46/33 & 79/55 & 76/82 & 93/92 & \textbf{96}/\textbf{98} & 72/80 & 78/91 & \textbf{96}/97 & 90/94 & 80/86 \\
\texttt{turn\_switch} & 41/42 & 62/54 & 40/61 & \textbf{84}/78 & 82/\textbf{84} & 66/61 & 61/56 & 44/45 & 61/59 & 31/27 \\
\bottomrule
\end{tabular*}
\end{table}

\FloatBarrier
\section{Real-Robot Setup}
\label{sec:app:real}

The platform is an AgileX Cobot Magic with two Piper arms and parallel grippers, a head camera, and a wrist camera on each arm. Demonstrations are collected by leader-follower teleoperation at 15\,fps; actions are 16-D absolute end-effector targets for the two arms, position, quaternion, and gripper, converted to the 20-D layout of Section~\ref{sec:method:sequence}. At test time the policy receives the head and wrist images and the current end-effector pose and executes four actions per policy update with the rolling sampler, using one network evaluation per policy update after initialization. Each policy update takes about 0.25\,s on a single NVIDIA RTX 4090 in the robot workstation.

\FloatBarrier
\clearpage
\section{Value Predictions During Unsuccessful Execution}
\label{sec:app:value}

\begin{figure}[htbp]
\centering
\includegraphics[width=\textwidth]{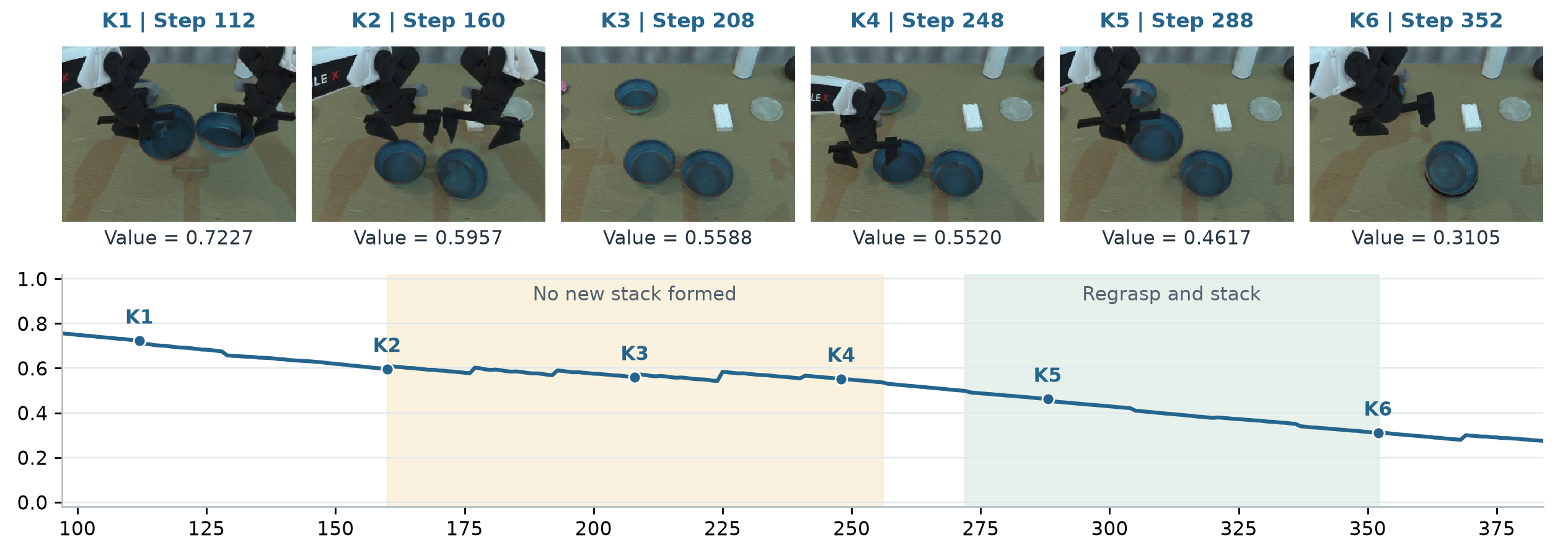}
\caption{\textbf{Trajectory 1: Three-bowl stacking, randomized.} Value decreases slowly while the bowls remain separate after unsuccessful placement, then decreases faster as the robot regrasps, lifts, and stacks two bowls.}
\label{fig:value_case_1}
\end{figure}

\begin{figure}[htbp]
\centering
\includegraphics[width=\textwidth]{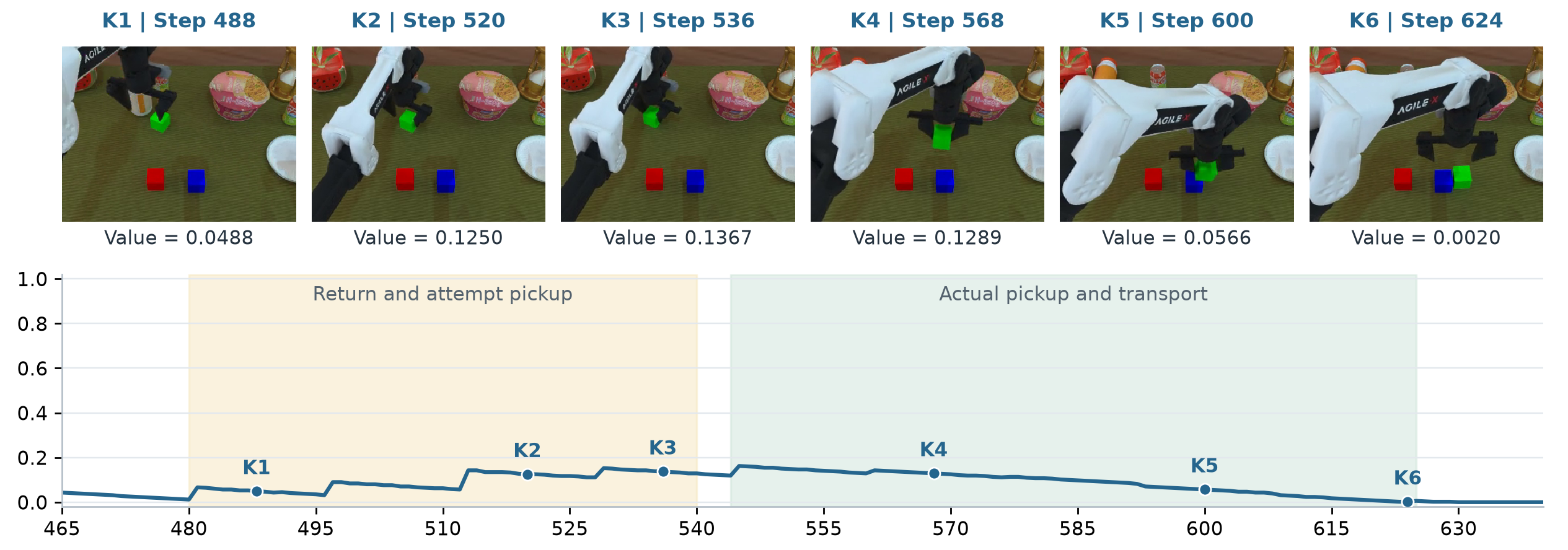}
\caption{\textbf{Trajectory 2: RGB block ordering, randomized.} Value rises as the robot returns to the uncollected green block and retries the grasp, then falls as the block is lifted, transported, and released.}
\label{fig:value_case_2}
\end{figure}

\begin{figure}[htbp]
\centering
\includegraphics[width=\textwidth]{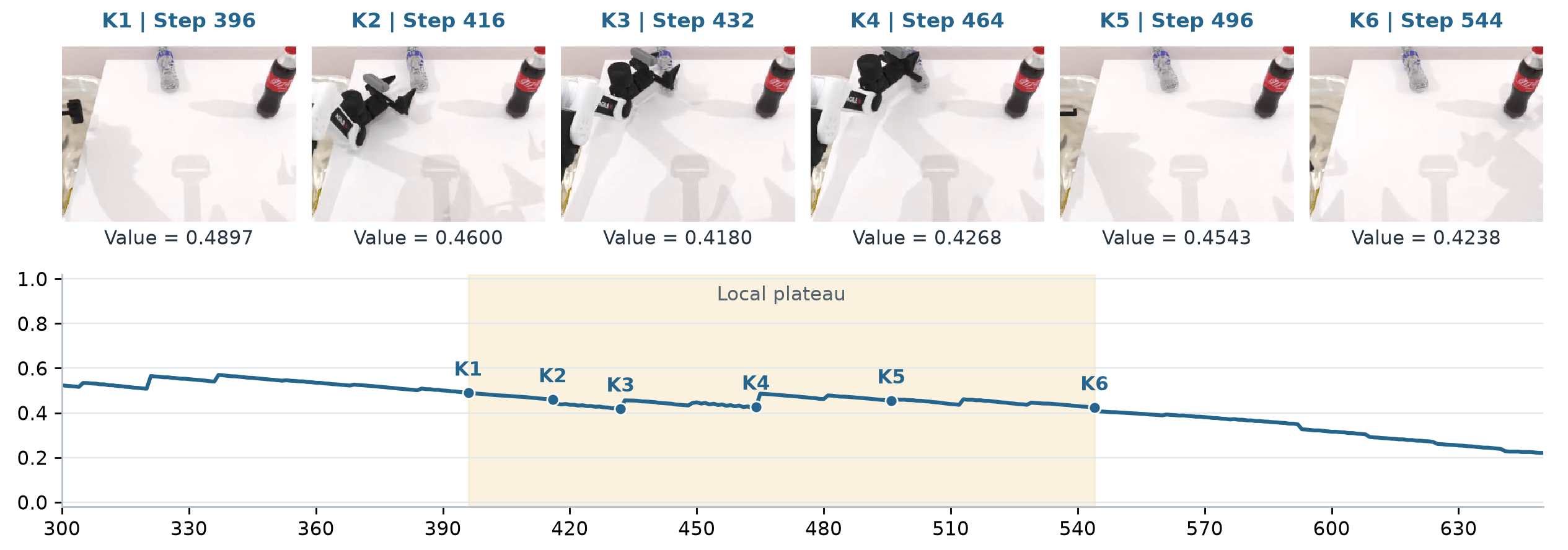}
\caption{\textbf{Trajectory 3: Bottle disposal, clean.} Value remains on a local plateau during repeated unsuccessful grasps while the bottle stays on the table.}
\label{fig:value_case_3}
\end{figure}

\begin{figure}[htbp]
\centering
\includegraphics[width=\textwidth]{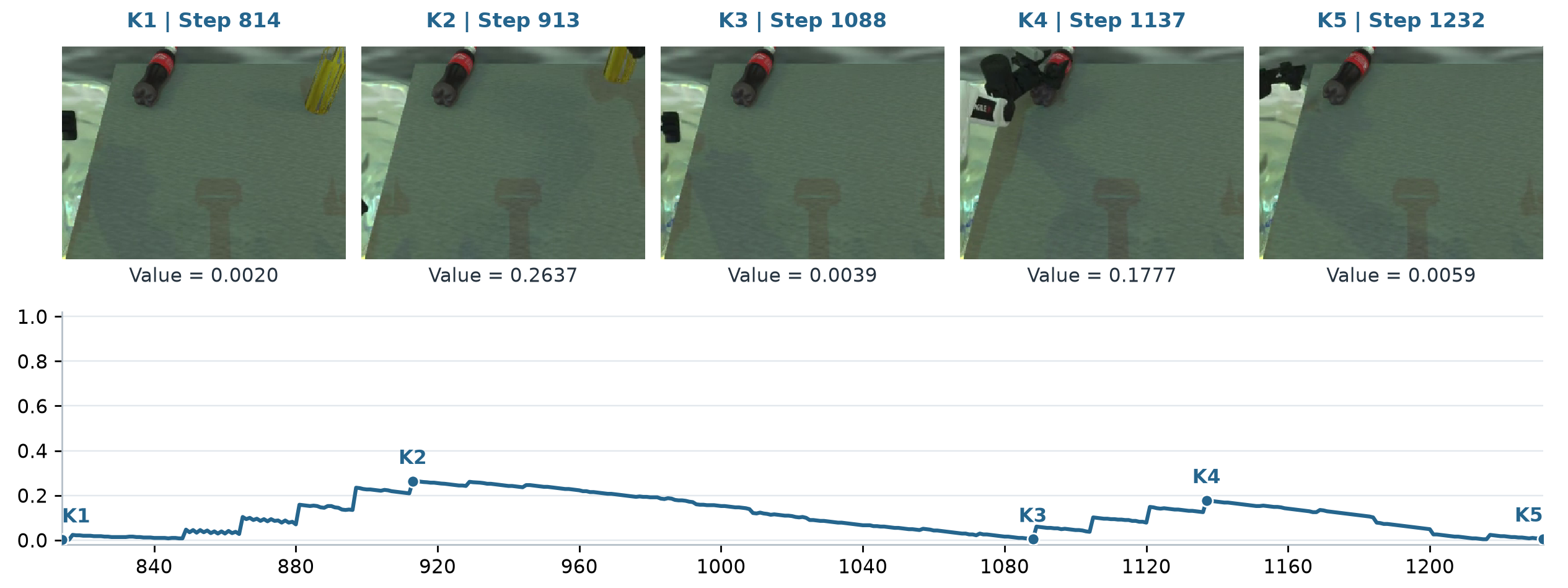}
\caption{\textbf{Trajectory 4: Bottle disposal, randomized.} Value shows two rise-and-fall cycles during manipulation retries, reflecting repeated revisions of the remaining-value estimate while the task remains unfinished.}
\label{fig:value_case_5}
\end{figure}

\begin{figure}[htbp]
\centering
\includegraphics[width=\textwidth]{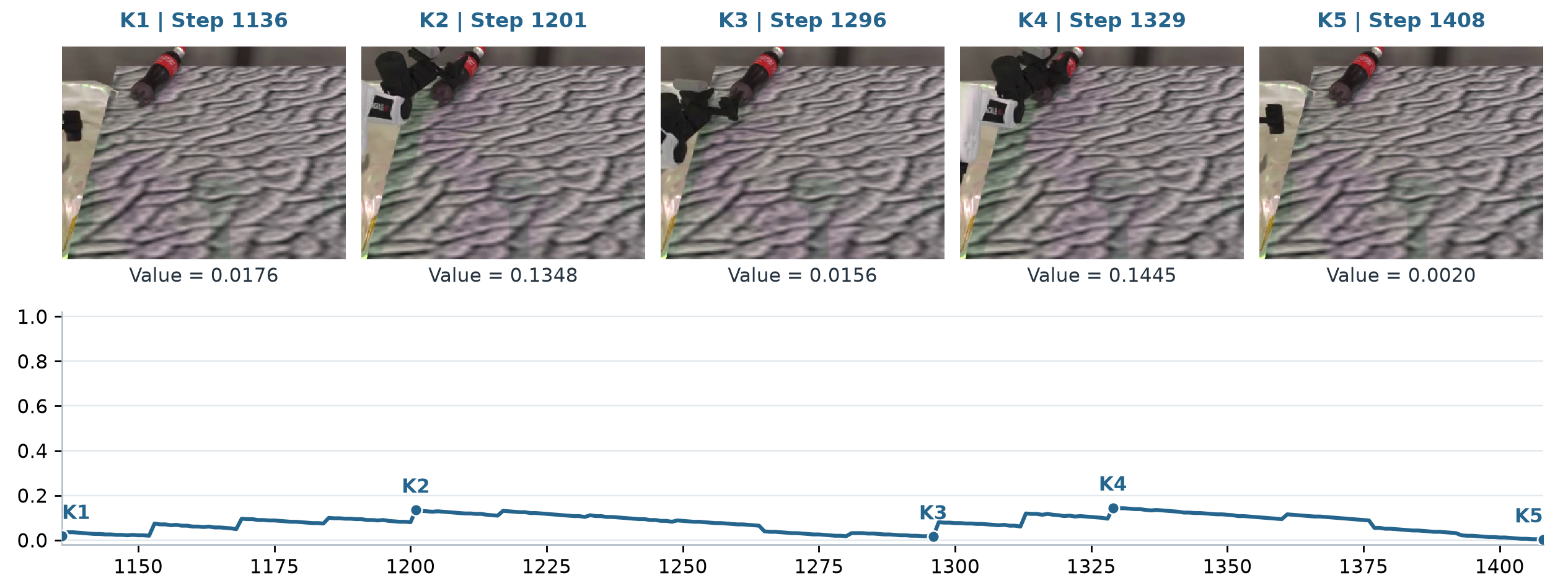}
\caption{\textbf{Trajectory 5: Bottle disposal, randomized.} Value rises and falls repeatedly during grasp retries while the bottle remains on the table, showing a response to repeated attempts.}
\label{fig:value_case_6}
\end{figure}

Table~\ref{tab:value_cases} pairs predicted values with observed behavior in five failed RoboTwin rollouts. Values are rescaled to $[0,1]$, with 1 corresponding to the start of a demonstration and 0 to its end. Figures~\ref{fig:value_case_1}--\ref{fig:value_case_6} show the corresponding video keyframes and unsmoothed value curves. The horizontal axes count executed actions, and the vertical axes show the rescaled values; the keyframe labels align observations with curve points at the same execution steps.

\begin{table}[htbp]
\centering
\caption{Observed behavior and predicted remaining value in five failed RoboTwin rollouts. Trajectory identifiers match the individual figures.}
\label{tab:value_cases}
\small
\setlength{\tabcolsep}{3pt}
\renewcommand{\arraystretch}{1.18}
\begin{tabular}{@{}p{0.18\textwidth}p{0.245\textwidth}p{0.215\textwidth}p{0.31\textwidth}@{}}
\toprule
Task and setting & Observed behavior & Executed action steps & Predicted remaining value \\
\midrule
Three-bowl stacking, randomized\newline Trajectory 1\newline Fig.~\ref{fig:value_case_1}
& Bowls remain separate after unsuccessful placement; then regrasp, lift, and stack two bowls
& $160\to248\to352$
& $0.596\to0.552\to0.311$; slow decrease (0.044 over 88 steps), then faster decrease (0.241 over 104 steps) \\
\addlinespace
RGB block ordering, randomized\newline Trajectory 2\newline Fig.~\ref{fig:value_case_2}
& Return to the uncollected green block and retry the grasp; then lift, transport, and release it
& $488\to520\to536$;\newline $568\to600\to624$
& Rises during grasp retries ($0.049\to0.125\to0.137$), then falls during lifting, transport, and release ($0.129\to0.057\to0.002$), reflecting changes in local task progress \\
\addlinespace
Bottle disposal, clean\newline Trajectory 3\newline Fig.~\ref{fig:value_case_3}
& Repeated unsuccessful grasping; the bottle remains on the table
& 396--544\newline (149 steps)
& Remains on a plateau during repeated unsuccessful grasping, fluctuating within 0.418--0.490 \\
\addlinespace
Bottle disposal, randomized\newline Trajectory 4\newline Fig.~\ref{fig:value_case_5}
& Repeated manipulation attempts; a bottle remains on the table
& $814\to913\to1088$\newline $\to1137\to1232$
& Two rise-and-fall cycles during manipulation retries ($0.002\to0.264\to0.004$\newline $\to0.178\to0.006$), reflecting repeated revisions of the remaining-value estimate while the task remains unfinished \\
\addlinespace
Bottle disposal, randomized\newline Trajectory 5\newline Fig.~\ref{fig:value_case_6}
& Repeated grasp attempts; the bottle remains on the table
& $1136\to1201\to1296$\newline $\to1329\to1408$
& Rises and falls repeatedly during grasp retries ($0.018\to0.135\to0.016$\newline $\to0.145\to0.002$), showing a response to repeated attempts \\
\bottomrule
\end{tabular}
\end{table}

\FloatBarrier

\section{Action Selection with World Modeling and Value Guidance}
\label{sec:app:value_guided}

We use jointly predicted values to select action candidates on three RoboTwin tasks, using rolling sampling with a model fine-tuned on all 50 RoboTwin tasks. For each block, we generate two candidates from different noise samples, maintaining $2^4=16$ candidate paths across four blocks. At each query, we select and execute the leading-block candidate with the larger predicted value decrease and retain the eight paths sharing that block. As the horizon advances, each retained path is extended with two candidates for the new trailing block, restoring the total to 16 paths. Table~\ref{tab:value_guided} shows higher success on all three tasks in both clean and randomized settings.

\begin{table}[htbp]
\centering
\caption{Value-guided action selection on three RoboTwin tasks. Both methods use the same model and the same 100 environment seeds per task in each setting. Each cell reports ordinary rolling / value-guided success rates.}
\label{tab:value_guided}
\small
\begin{tabular}{lcc}
\toprule
Task & Clean & Randomized \\
\midrule
\texttt{handover\_block} & 57.0\%\,/\,\textbf{75.0\%} & 52.0\%\,/\,\textbf{71.0\%} \\
\texttt{pick\_diverse\_bottles} & 79.0\%\,/\,\textbf{89.0\%} & 80.0\%\,/\,\textbf{86.0\%} \\
\texttt{pick\_dual\_bottles} & 82.0\%\,/\,\textbf{100.0\%} & 87.0\%\,/\,\textbf{96.0\%} \\
\bottomrule
\end{tabular}
\end{table}

\end{document}